\documentclass[letterpaper]{article}
\usepackage[preprint]{aaai2027}
\usepackage[hyphens]{url}
\usepackage{graphicx}
\usepackage{natbib}
\usepackage{caption}
\usepackage{amsmath,amssymb}
\usepackage{booktabs}
\usepackage[table]{xcolor}
\providecommand{\corresponding}{\textsuperscript{*}}

\definecolor{seasonhighlight}{RGB}{220,220,251}
\definecolor{seasoncheck}{RGB}{0,150,45}
\newcommand{\tfyes}{\textcolor{seasoncheck}{\checkmark}}
\newcommand{\tfno}{\textcolor{red}{\ensuremath{\times}}}

\title{Where Does the Video Go? Tracing and Steering Visual Evidence Flow for Hallucination Mitigation in VideoLLMs}
\author{
    Yukun He,
    Ke Liang\corresponding,
    Tianrui Liu\corresponding,
    Xiaoli Liang,
    Jun-Jie Huang\corresponding
}
\affiliations{
    College of Computer Science and Technology\\
    National University of Defense Technology, Changsha, China\\
    \{kunhe4731, liangke200694\}@gmail.com\\
    \{trliu, liangxiaoli25, jjhuang\}@nudt.edu.cn
}

\begin{document}

\maketitle

\begin{abstract}
Video Large Language Models (VideoLLMs) remain prone to spatial and temporal hallucinations. Existing methods often treat these two types of hallucination in isolation, steering model decoding through spatial or temporal perturbations. However, spatial and temporal understanding jointly emerge from a unified causal encoding process through which visual evidence propagates within the language model. By analyzing this process, we uncover a coarse-to-fine visual evidence pathway: the model first organizes and broadly integrates video information within and across frames, then selectively retrieves query-relevant evidence, and finally consolidates it into answer representations. Building on this finding, we propose Retrieval-Head Contrastive Decoding (RHCD), a training-free method that dynamically identifies query-relevant retrieval heads based on changes in visual attention induced by query conditioning. RHCD contrasts normal decoding with a counterfactual branch that suppresses the visual readout of these heads, thereby strengthening predictions supported by visual evidence. Experiments on video hallucination and general video understanding benchmarks demonstrate that RHCD effectively improves visual faithfulness without additional training or perturbing the input video. Code will be available at \url{https://github.com/yu-kun-he/RHCD}.
\end{abstract}

\section{Introduction}

Video large language models promise to answer questions about actions, objects, events, and temporal relations in videos. Their failures, however, are often not failures of visual encoding alone. A model may receive the relevant frames, form a plausible internal representation, and still produce an answer that is more consistent with a frequent linguistic pattern than with the video. This behavior is especially damaging in hallucination benchmarks, where a correct answer frequently depends on a small visual event, a brief transition, or an action that contradicts a superficially plausible prior.

Most mitigation methods approach this problem from the outside. They modify the input, add evidence prompts, construct negative visual conditions, edit hidden states, or contrast multiple decoding branches. These interventions can be effective, but they leave a central mechanistic question unresolved: after the visual tokens enter a VideoLLM, \emph{how is visual evidence transported, selected, and used by the tokens that make the answer?} Without this account, it is hard to tell whether an intervention reinforces genuine visual grounding or merely shifts the model's output bias.

\begin{figure}[!t]
    \centering
    \includegraphics[width=\columnwidth]{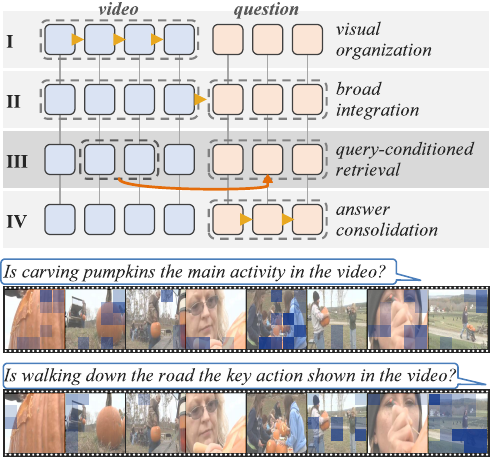}
    \caption{Visual evidence flow in a VideoLLM. Top: the four stages that visual evidence passes through with increasing depth. Bottom: positive differential attention for two questions about the same video (each question's attention minus the other's, keeping only positive values); darker tiles indicate larger differences. Different questions retrieve different frames and regions, and this question-driven retrieval varies systematically with depth, being most pronounced in stage III (shown here).}
    \label{fig:overview}
\end{figure}

This paper investigates the internal pathway from video to answer in video-first VideoLLMs. Under the unidirectional causal attention of autoregressive models, visual tokens that precede the question cannot be directly conditioned on the subsequent query; their representations are instead jointly shaped by the video content and the model's intrinsic visual priors. Consequently, query and answer tokens must actively retrieve, integrate, and compress task-relevant evidence from the visual prefix. Motivated by this structural asymmetry, we do not equate visual attention with effective grounding. Instead, we trace across model depth how visual information propagates, how the query selectively retrieves visual evidence, and how that evidence is progressively consolidated into stable answer representations.

Our analyses reveal a consistent functional progression. In Stage I (visual organization), visual tokens establish a local representation of the video. In Stage II (broad integration), query tokens form a broad bridge to the visual stream: visual access increases, but it remains diffuse rather than evidence-selective. In Stage III (query-conditioned retrieval), a small subset of middle-late attention heads becomes query conditioned: holding the video fixed while changing the question redirects their attention to different visual regions. In Stage IV (answer consolidation), the model consolidates its answer. The answer-side state becomes increasingly stable, while its direct attention to visual tokens decreases. The video has not literally disappeared; rather, its relevant information has been compressed into a smaller set of textual and answer-side states.

This observation suggests that effective hallucination mitigation should target the attention heads responsible for query-relevant visual retrieval rather than perturbing visual representations globally. We therefore propose \textbf{Retrieval-Head Contrastive Decoding (RHCD)}. For each sample, RHCD compares the visual-attention distributions of candidate heads before and after query conditioning and uses their Jensen--Shannon divergence to quantify the resulting redirection of visual retrieval. Within each candidate layer, it dynamically selects the top-$K$ heads under this score. RHCD then performs dual-branch decoding: the base branch follows the original forward pass, while the counterfactual branch removes only the visual-value contributions aggregated by the selected retrieval heads, preserving their non-visual computation. By contrasting the logits of the two branches, RHCD strengthens predictions genuinely supported by query-relevant visual evidence, without perturbing the input video or requiring additional training.

\begin{figure*}[!t]
    \centering
    \includegraphics[width=\textwidth]{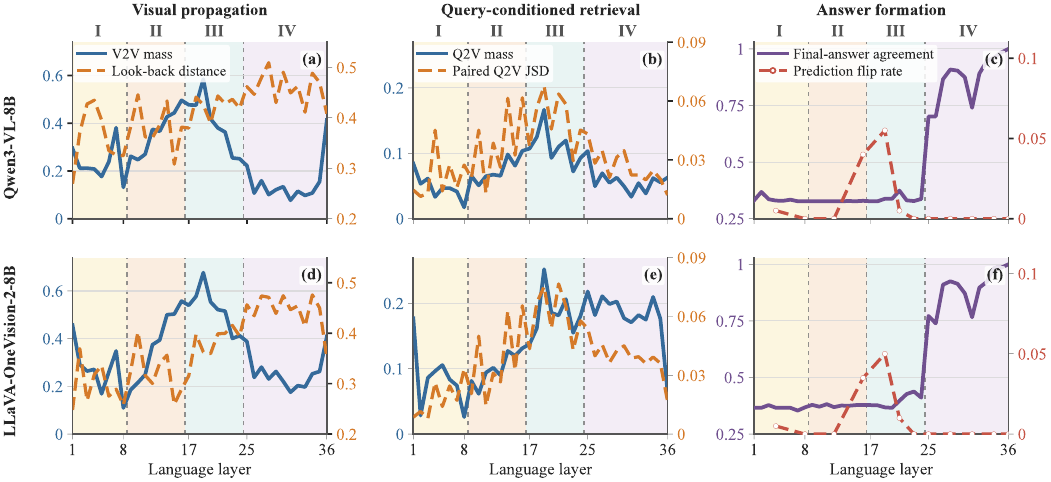}
    \caption{Layerwise evidence for a shared four-stage visual-evidence pathway in Qwen3-VL-8B (top) and LLaVA-OneVision-2-8B (bottom). \textbf{(a, d)} Visual-to-visual (V2V) attention mass and normalized look-back distance. \textbf{(b, e)} Full-query query-to-visual (Q2V) attention mass and the Jensen--Shannon divergence (JSD) between the Q2V attention of two questions about the same clip. \textbf{(c, f)} Agreement between each layer's candidate prediction and the final answer, together with the prediction flip rate after removing query-token visual readout at selected layers. Both models exhibit transitions near L8, L17, and L25, separating visual organization, broad integration, query-conditioned retrieval, and answer consolidation. The analysis uses 1,000 BQA/MCQ questions on 500 VidHalluc clips, two per clip.}
    \label{fig:flow_analysis}
\end{figure*}

\begin{figure*}[!t]
    \centering
    \includegraphics[width=\textwidth]{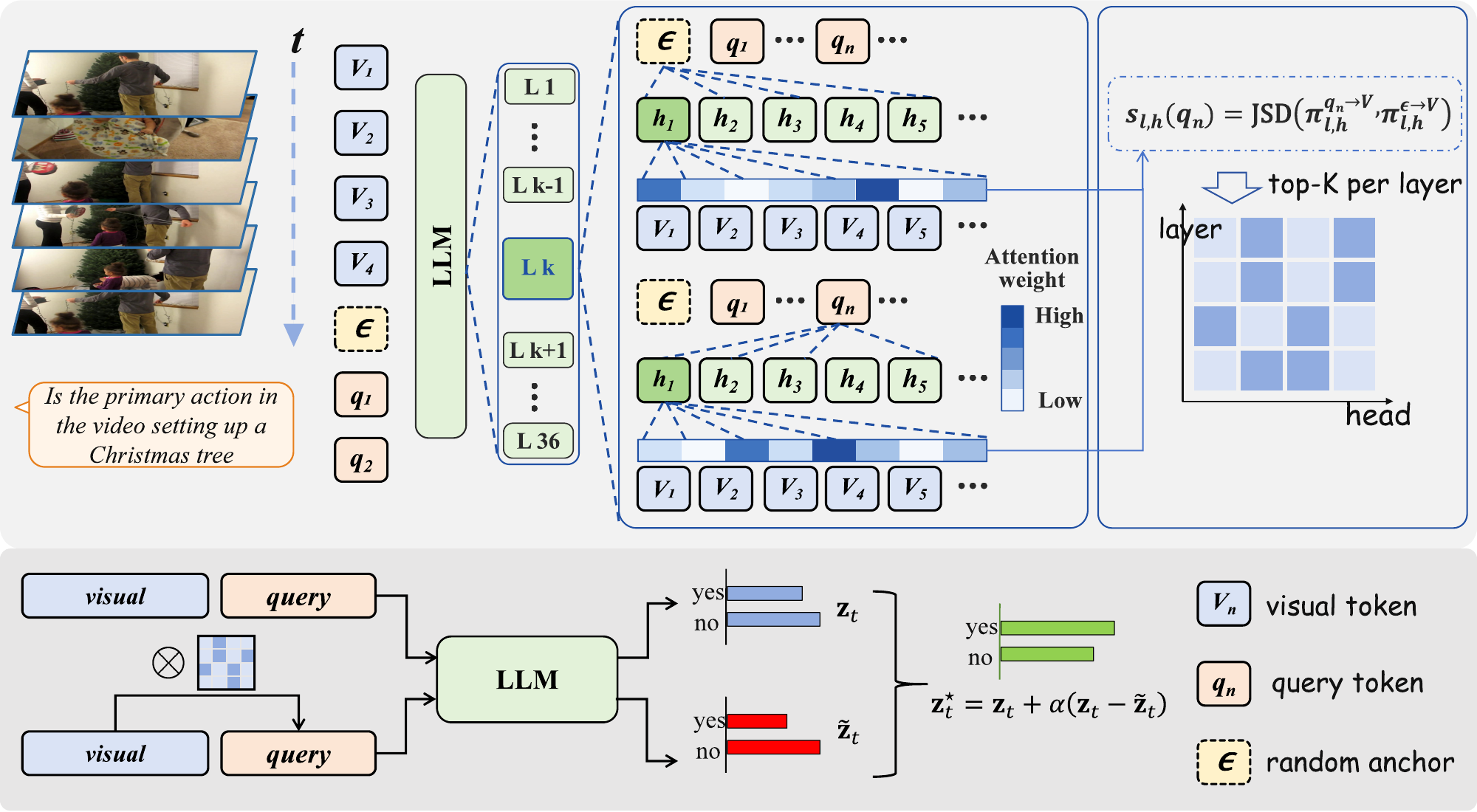}
    \caption{Retrieval-Head Contrastive Decoding (RHCD). \textbf{Top:} RHCD scores candidate heads from query-conditioned changes in visual attention and dynamically selects the top-$K$ retrieval heads in each layer. \textbf{Bottom:} a clean branch and a counterfactual branch that removes only the selected heads' visual-value readout produce paired logits, whose contrast strengthens predictions supported by query-relevant visual evidence.}
    \label{fig:rhcd}
\end{figure*}

Figure~\ref{fig:overview} presents the intuition. The same visual sequence is not read in one step. It passes through a layerwise route from visual organization, to broad integration, to query-conditioned retrieval, and finally to answer consolidation. Figure~\ref{fig:flow_analysis} supplies the quantitative evidence for this route, and Figure~\ref{fig:rhcd} turns this mechanism into a decoding procedure.

Our contributions are threefold:
\begin{itemize}
    \item We introduce a layerwise account of visual evidence flow in video-first VideoLLMs, separating visual organization, broad integration, query-conditioned retrieval, and answer consolidation.
    \item We introduce a sample-adaptive retrieval-head discovery criterion that quantifies query-induced shifts in visual attention with Jensen--Shannon divergence and dynamically selects the top-$K$ query-relevant heads in each retrieval layer.
    \item We propose RHCD, a training-free contrastive decoding method, and demonstrate its effectiveness on video hallucination and general video understanding benchmarks.
\end{itemize}

\section{Related Work}

\subsection{Video Large Language Models}

Visual-language interfaces such as Flamingo, BLIP-2, and LLaVA connected pretrained visual encoders to language models \citep{alayrac2022flamingo,li2023blip2,liu2023llava}, and Video-ChatGPT extended visual instruction tuning to video \citep{maaz2024videochatgpt}. Later VideoLLMs mainly differ in how they compress frame features, e.g., the Video Q-Former of Video-LLaMA \citep{zhang2023videollama}, pre-projection alignment in Video-LLaVA \citep{lin2023videollava}, and the spatial-temporal connector of VideoLLaMA~2 \citep{cheng2024videollama2}. Our backbones, Qwen3-VL and LLaVA-OneVision-2, build on Qwen2.5-VL and LLaVA-OneVision \citep{bai2025qwen3vl,an2026llavaov2,bai2025qwen25vl,li2024llavaonevision}. All of them feed the language model a visual prefix from which later text tokens must recover evidence; how this evidence is routed inside the model remains less understood.

\subsection{Mechanistic Analysis of VideoLLMs}

Mechanistic studies of image MLLMs reveal depth-dependent cross-modal transfer \citep{zhang2024crossmodalflow} and middle-layer components associated with visual grounding and object hallucination \citep{jiang2024devils}. For video, attention knockout separates inter-frame communication from language-side readout \citep{gou2025empirical}; causal perturbations show that temporal information emerges mainly from order-sensitive inter-frame interactions rather than positional encodings alone \citep{shi2025causality}; and flow mapping identifies a progression from temporal aggregation to video-language integration and answer formation \citep{kim2026mapflow}. These results motivate a layered view of video reasoning, but broad visual access is not query-specific retrieval, and task-level pathways do not reveal the route used by an individual query. We therefore trace evidence flow layer by layer, contrasting different questions about the same clip.

\subsection{VideoLLM Hallucination Mitigation}

Among video hallucination mitigation methods, TA-AE derives temporal steering directions from videos with different temporal fidelity \citep{cai2025taae}; DINO-HEAL reweights video features with spatial saliency from DINOv2 \citep{li2025vidhalluc,oquab2024dinov2}; SmartSight selects responses by diagnosing temporal attention collapse \citep{sun2025smartsight}; and Chimera estimates frame-level risk for training-free mitigation \citep{yang2026chimera}. Contrastive methods weaken the visual input, as in VCD for images \citep{leng2024vcd}, TCD for temporal cues \citep{zhang2024eventhallusion}, and SEASON for spatiotemporal perturbations \citep{wu2025season}. ASCD directly steers cross-modal attention \citep{wang2025ascd}, while MaskCD masks fixed image-related heads to form a contrastive branch \citep{deng2025maskcd}. These methods show that visual routes are actionable, but their counterfactuals are usually predefined or task-level, and spatial and temporal hallucinations are often handled separately. RHCD instead removes only the visual-value readout of retrieval heads selected per sample from query-induced attention shifts, leaving the video and other computation intact.

\section{Tracing Visual Evidence Flow}

\subsection{Analysis Metrics}

Because visual tokens precede the query under causal attention, a video-first VideoLLM has to organize the video within the visual prefix before later text states can retrieve and consolidate the required evidence. We trace this process in two 36-layer models, Qwen3-VL-8B and LLaVA-OneVision-2-8B, on 1,000 BQA/MCQ questions from 500 VidHalluc clips (two per clip), using the following measures.

Let $\mathcal{V}$ and $\mathcal{Q}$ denote the sets of visual- and query-token positions, respectively, and let $A_{\ell,h}(i,j)$ be the attention from position $i$ to $j$ at head $h$ of layer $\ell$. Define $\mathcal{V}_{<i}=\{j\in\mathcal{V}\mid j<i\}$. For a source set $\mathcal{S}\in\{\mathcal{V},\mathcal{Q}\}$, its average attention mass to visual tokens is
\begin{equation}
M_{\mathcal{S}\rightarrow V}^{(\ell)}
=
\frac{1}{|\mathcal{S}|H}
\sum_{i\in\mathcal{S}}
\sum_{h=1}^{H}
\sum_{j\in\mathcal{V}_{<i}}
A_{\ell,h}(i,j).
\label{eq:qv_mass}
\end{equation}
Setting $\mathcal{S}=\mathcal{V}$ gives \emph{V2V mass} (communication among visual tokens), and $\mathcal{S}=\mathcal{Q}$ gives \emph{Q2V mass} (how strongly the full query reads the visual prefix).

The normalized \emph{V2V look-back distance} measures the range of visual propagation:
\begin{equation}
D_{V\rightarrow V}^{(\ell)}
=
\mathbb{E}_{i,h;\,j\sim\bar A_{\ell,h}(i,\mathcal{V}_{<i})}
\left[\frac{r_i-r_j}{r_i-1}\right],
\label{eq:v2v_lookback}
\end{equation}
where $i$ (excluding the first visual token) and $h$ are sampled uniformly, $\bar A$ is attention renormalized over preceding visual tokens, and $r_i$ is the index of token $i$ among the visual tokens; larger values indicate attention to more distant predecessors.

To measure query-induced changes in visual retrieval, we compute the \emph{paired Q2V JSD} between two questions $q_a$ and $q_b$ about the same clip, with query-token positions $\mathcal{Q}^{(q)}$:
\begin{equation}
\begin{aligned}
p_{\ell,h}^{(q)}(j)
&=
\frac{\sum_{i\in\mathcal{Q}^{(q)}}A_{\ell,h}(i,j)}
{\sum_{i\in\mathcal{Q}^{(q)}}\sum_{k\in\mathcal{V}}A_{\ell,h}(i,k)},\\
J_{\mathrm{pair}}^{(\ell)}
&=
\frac{1}{H}\sum_{h=1}^{H}
\operatorname{JSD}\!\left(
p_{\ell,h}^{(q_a)},p_{\ell,h}^{(q_b)}
\right).
\end{aligned}
\label{eq:visual_distribution}
\end{equation}
Since the video is fixed, this divergence reflects only how the query redirects visual attention. \emph{Final-answer agreement} checks whether each layer's candidate prediction (the final normalization and LM head applied to its hidden state at the answer position, restricted to the answer options) matches the final answer, tracing when the decision stabilizes. \emph{Prediction flip rate}, the fraction of predictions that change after removing query-token visual readout at a selected layer, complements these attention measures causally.

\subsection{Four-Stage Visual Evidence Flow}

Figure~\ref{fig:flow_analysis} reveals a similar four-stage process in both models. In Stage I (L1--8), low V2V mass and short look-back distance indicate local visual organization, while Q2V mass and answer agreement stay low. In Stage II (L9--16), rising V2V mass, look-back distance, and Q2V mass show that visual tokens integrate across frames while the query accesses the video broadly but not yet selectively. In Stage III (L17--24), paired Q2V JSD and prediction flip rate peak: different questions redirect a small subset of heads toward different evidence, and removing query-token visual readout here is most likely to change the answer. In Stage IV (L25--36), final-answer agreement rises as flip rate declines, indicating that retrieved evidence has been consolidated into answer-side states. RHCD therefore intervenes at this selective, causally influential retrieval stage.

\begin{table*}[!t]
\centering
\fontsize{9}{10}\selectfont
\setlength{\tabcolsep}{1.6pt}
\renewcommand{\arraystretch}{1.01}
\begin{tabular*}{\textwidth}{@{\extracolsep{\fill}}l c cccc cccccc ccc@{}}
\toprule
& \multicolumn{1}{c}{Training-} & \multicolumn{4}{c}{VidHalluc} &
\multicolumn{6}{c}{VideoHallucer} & \multicolumn{3}{c}{Vript-HAL} \\
\cmidrule(lr){3-6}\cmidrule(lr){7-12}\cmidrule(lr){13-15}
Models & free & BQA & MCQ & TSH & AVG &
ORH & TPH & SDH & EFH & ENFH & AVG & Precision & Recall & F1 \\
\midrule
Qwen3-VL-8B
& - & 73.68 & 91.18 & 80.33 & 81.73
& 76.25 & 74.43 & 82.50 & 57.50 & 79.00 & 73.94
& 71.14 & 34.25 & 45.35 \\
+TCD
& \tfyes & 74.46 & 91.21 & 82.00 & 82.55
& 76.25 & 75.85 & 83.25 & 59.00 & 79.00 & 74.67
& \textbf{71.94} & 36.36 & 47.50 \\
+SEASON
& \tfyes & 75.93 & 91.21 & 81.00 & 82.71
& 76.25 & 76.14 & 82.50 & 59.75 & 79.00 & 74.73
& 69.72 & 36.38 & 47.12 \\
+Video-OPD
& \tfno & 74.83 & 91.23 & 82.33 & 82.80
& 75.75 & 76.14 & 82.75 & 58.25 & 79.50 & 74.48
& 70.24 & 35.23 & 46.14 \\
+VPPO
& \tfno & 74.74 & 90.72 & 82.50 & 82.65
& 76.50 & 75.28 & \textbf{84.00} & 59.00 & 79.75 & 74.91
& 70.12 & 37.28 & 47.97 \\
+\textbf{\emph{RHCD} (Ours)}
& \tfyes & \textbf{79.44} & \textbf{91.28} & \textbf{84.83} & \underline{\textbf{85.18}}
& \textbf{78.00} & \textbf{78.69} & 83.25 & \textbf{63.25} & \textbf{83.50} & \underline{\textbf{77.34}}
& 70.58 & \textbf{38.76} & \underline{\textbf{49.32}} \\
\midrule
LLaVA-OneVision-2-8B
& - & 80.51 & 91.25 & 89.83 & 87.20
& 78.00 & 75.85 & 86.50 & 61.25 & 79.50 & 76.22
& \textbf{74.10} & 23.41 & 35.18 \\
+TCD
& \tfyes & 80.51 & \textbf{91.37} & 90.17 & 87.35
& 78.50 & 76.14 & 86.50 & \textbf{62.00} & 79.50 & 76.53
& \textbf{74.10} & 25.32 & 37.18 \\
+SEASON
& \tfyes & 80.51 & 91.28 & 89.83 & 87.21
& \textbf{79.75} & 75.85 & \textbf{87.00} & 61.25 & 79.50 & 76.67
& 70.50 & 25.97 & 37.43 \\
+\textbf{\emph{RHCD} (Ours)}
& \tfyes & 80.51 & 91.25 & \textbf{91.83} & \underline{\textbf{87.87}}
& \textbf{79.75} & \textbf{77.84} & 86.50 & 61.25 & 79.50 & \underline{\textbf{76.97}}
& 73.25 & \textbf{26.49} & \underline{\textbf{38.04}} \\
\bottomrule
\end{tabular*}
\caption{Comparison of post-training methods Video-OPD (arXiv'26) and VPPO (ICLR'26), and contrastive decoding methods TCD (arXiv'24), SEASON (CVPR'26), and RHCD (Ours), on two VideoLLMs across three video hallucination benchmarks: VidHalluc, VideoHallucer, and Vript-HAL.}
\label{tab:main_results}

\vspace{5pt}
\fontsize{9}{10}\selectfont
\setlength{\tabcolsep}{1.2pt}
\renewcommand{\arraystretch}{1.01}
\begin{tabular*}{\textwidth}{@{\extracolsep{\fill}}l c cccc ccc ccc@{}}
\toprule
& \multicolumn{1}{c}{Training-} &
\multicolumn{4}{c}{Hallucination} &
\multicolumn{3}{c}{Temporal Understanding} &
\multicolumn{3}{c}{General Understanding} \\
\cmidrule(lr){3-6}\cmidrule(lr){7-9}\cmidrule(lr){10-12}
Models & free & VidHalluc & VideoHallucer & Vript-HAL & AVG &
TempCompass & TVBench & AVG & Video-MME & MVBench & AVG \\
\midrule
GPT-4o & - & 81.2 & 53.3 & 49.3 & 67.3 & 73.8 & 39.9 & 56.9 & 71.9 & 49.1 & 60.5 \\
Gemini 1.5 Pro & - & 72.8 & 37.8 & 27.0 & 55.3 & 67.1 & 47.6 & 57.4 & 75.0 & 60.5 & 67.8 \\
\midrule
Qwen3-VL-8B
& - & 81.7 & 73.9 & 45.4 & 77.8 & 75.1 & 50.5 & 62.8 & 55.7 & 62.5 & 59.1 \\
+TCD
& \tfyes & 82.6 & 74.7 & 47.5 & 78.6 & 75.5 & 50.6 & 63.1 & 56.3 & 63.3 & \underline{\textbf{59.8}} \\
+SEASON
& \tfyes & 82.7 & 74.7 & 47.1 & 78.7
& \textbf{76.0} & 51.1 & 63.6 & 56.0 & \textbf{63.4} & 59.7 \\
+Video-OPD
& \tfno & 82.8 & 74.5 & 46.1 & 78.6 & 75.4 & 50.9 & 63.2 & 55.8 & 62.8 & 59.3 \\
+VPPO
& \tfno & 82.7 & 74.9 & 48.0 & 78.8 & 75.3 & 51.0 & 63.2 & 55.6 & 63.3 & 59.4 \\
+\textbf{\emph{RHCD} (Ours)}
& \tfyes & \textbf{85.2} & \textbf{77.3} & \textbf{49.3} & \underline{\textbf{81.3}}
& 75.8 & \textbf{51.9} & \underline{\textbf{63.9}}
& \textbf{56.6} & 63.0 & \underline{\textbf{59.8}} \\
\midrule
LLaVA-OneVision-2-8B
& - & 87.2 & 76.2 & 35.2 & 81.7 & 78.2 & 49.0 & 63.6 & 58.8 & 62.2 & 60.5 \\
+TCD
& \tfyes & 87.4 & 76.5 & 37.2 & 81.9 & 78.4 & 49.8 & 64.1 & 58.8 & 62.3 & 60.6 \\
+SEASON
& \tfyes & 87.2 & 76.7 & 37.4 & 81.9
& 78.4 & 50.2 & 64.3
& 59.0 & \textbf{63.1} & \underline{\textbf{61.0}} \\
+\textbf{\emph{RHCD} (Ours)}
& \tfyes & \textbf{87.9} & \textbf{77.0} & \textbf{38.0} & \underline{\textbf{82.4}}
& \textbf{78.7} & \textbf{51.1} & \underline{\textbf{64.9}}
& \textbf{59.3} & 62.4 & 60.9 \\
\bottomrule
\end{tabular*}
\caption{Comparison of post-training methods and contrastive decoding methods on two VideoLLMs across hallucination, temporal, and general video-understanding benchmarks.}
\label{tab:general_results}
\end{table*}

\section{Methodology}

\subsection{Dynamic Retrieval-Head Selection}

Stage III concentrates query-relevant visual retrieval in a small subset of heads. RHCD selects these heads online for each sample and current text position.

Let $\mathcal{V}$ denote the visual-token positions. To obtain a query-independent visual reference, we place a random anchor $\epsilon$ immediately before the query, whose input embedding is sampled from the statistics of the vocabulary embeddings (per-dimension mean and standard deviation, fixed seed). Because $\epsilon$ precedes the query and carries no semantic content, its attention over visual tokens provides a query-independent visual reference. At a query or decoding position $x$, we normalize each head's attention over visual tokens:
\begin{equation}
\pi_{\ell,h}^{x\rightarrow V}(j)
=
\frac{A_{\ell,h}(x,j)}
{\sum_{k\in\mathcal{V}}A_{\ell,h}(x,k)},
\qquad j\in\mathcal{V},
\label{eq:rhcd_visual_distribution}
\end{equation}
We then score query-induced retrieval redirection and select the top-$K$ heads in each candidate layer:
\begin{equation}
\begin{aligned}
s_{\ell,h}(x)
&=
\operatorname{JSD}\!\left(
\pi_{\ell,h}^{x\rightarrow V},
\pi_{\ell,h}^{\epsilon\rightarrow V}
\right),\\
\mathcal{H}_{\ell}(x)
&=
\operatorname{TopK}_{h}
\bigl(s_{\ell,h}(x),K\bigr).
\end{aligned}
\label{eq:rhcd_head_score}
\end{equation}
We use retrieval layers $\mathcal{L}_{R}=\{17,\ldots,24\}$ and $K=4$ by default. The budget is fixed, but head identities vary across samples, layers, and text positions. Selection uses neither labels nor training.

\subsection{Retrieval-Head Contrastive Decoding}

RHCD maintains a clean branch and a counterfactual branch with the same video, query, and generated prefix. For a selected retrieval head $(\ell,h)$ at position $x$, the counterfactual branch removes only the value information read from visual tokens:
\begin{equation}
\widetilde{o}_{\ell,h}(x)
=
o_{\ell,h}(x)
-
\rho
\sum_{j\in\mathcal{V}}
A_{\ell,h}(x,j)V_{\ell,h}(j).
\label{eq:rhcd_visual_readout}
\end{equation}
Here, $\rho\in(0,1]$ controls the fraction of visual readout removed. All unselected heads and the selected heads' non-visual contributions remain unchanged. The visual-prefix cache is shared, while the two branches maintain separate query and generation caches so that the intervention propagates causally.

Let $\mathbf{z}_t$ and $\widetilde{\mathbf{z}}_t$ denote the clean and counterfactual logits at decoding step $t$. RHCD combines them as
\begin{equation}
\mathbf{z}_t^{*}
=
\mathbf{z}_t
+
\alpha\left(
\mathbf{z}_t-\widetilde{\mathbf{z}}_t
\right),
\label{eq:rhcd}
\end{equation}
where $\alpha\geq0$ controls the contrast strength. The logit difference estimates the component supported by query-conditioned visual retrieval; adding it to the clean logits strengthens visually grounded predictions. Equation~\ref{eq:rhcd} is applied at every generation step.

\begin{figure*}[!t]
    \centering
    \includegraphics[width=\textwidth]{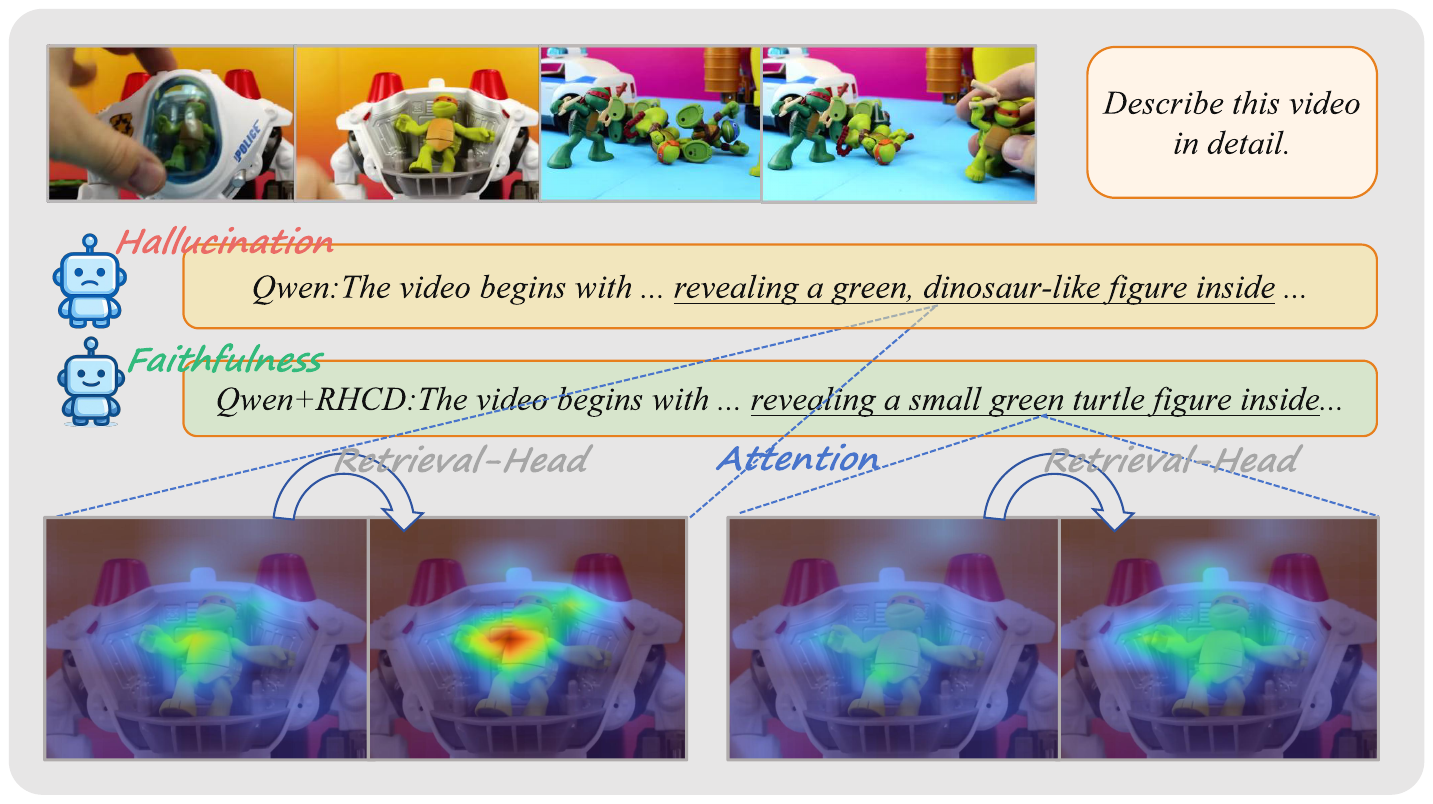}
    \caption{Qualitative visualization on Vript-HAL. The base model hallucinates a ``dinosaur-like figure,'' whereas RHCD correctly identifies a ``small green turtle figure.'' Compared with the original attention, the attention of the selected retrieval heads more clearly reveals which visual regions the model is focusing on.}
    \label{fig:visualization}
\end{figure*}

\section{Experiments}

\subsection{Experimental Setup}

\paragraph{Benchmarks and metrics.}
We evaluate video hallucination on \emph{VidHalluc} \citep{li2025vidhalluc}, \emph{VideoHallucer} \citep{wang2024videohallucer}, and \emph{Vript-HAL} \citep{yang2024vript}. The first two contain closed-form binary and multiple-choice questions on visual presence, object relations, semantic details, factual consistency, and temporal reasoning, for which we report subtask accuracy. Vript-HAL evaluates open-ended video descriptions with the official HALScorer precision, recall, and F1. We further report accuracy on temporal understanding (TempCompass \citep{liu2024tempcompass} and TVBench \citep{cores2025tvbench}) and general video understanding (Video-MME \citep{fu2025videomme} and MVBench \citep{li2024mvbench}).

\paragraph{Models and baselines.}
We use Qwen3-VL-8B \citep{bai2025qwen3vl} and LLaVA-OneVision-2-8B \citep{an2026llavaov2} as base VideoLLMs and compare RHCD with the training-free contrastive decoding methods TCD \citep{zhang2024eventhallusion} and SEASON \citep{wu2025season}. For Qwen3-VL-8B, we also include the post-training methods Video-OPD \citep{li2026videoopd} and VPPO \citep{huang2026vppo}. Within each backbone, all methods share the same frames, prompts, and answer parsers.

\paragraph{Implementation details.}
We uniformly sample 16 frames at $224\times224$ resolution. For both backbones, RHCD intervenes in L17--24 and selects $K=4$ heads per layer using JSD, with $\rho=1.0$ for Qwen3-VL and $\rho=0.5$ for LLaVA-OneVision. For all three contrastive decoding methods, we tune $\alpha\in[0,2]$ in steps of 0.1 on each task and report the best result. All experiments are conducted on NVIDIA GeForce RTX 4090 GPUs with bf16, batch size 1, and greedy decoding.

\subsection{Main Results}

\paragraph{Video hallucination.}
As shown in Table~\ref{tab:main_results}, RHCD achieves the best aggregate hallucination performance on both backbones. On Qwen3-VL-8B, it improves the base model by 3.45, 3.40, and 3.97 points on VidHalluc, VideoHallucer, and Vript-HAL F1, surpassing both contrastive decoding and post-training methods without any training. On LLaVA-OneVision-2-8B, RHCD is also best on all three, with gains of 0.67, 0.75, and 2.86 points. On Vript-HAL, the F1 gains mainly come from higher recall, indicating more complete rather than more conservative descriptions.

\begin{table}[!t]
\centering
\fontsize{9}{10}\selectfont
\setlength{\tabcolsep}{5pt}
\begin{tabular}{@{}lcc@{}}
\toprule
Method & Short-answer QA & Captioning (per token) \\
\midrule
TCD & \textbf{1.73$\times$} & 2.02$\times$ \\
SEASON & 3.26$\times$ & 3.32$\times$ \\
RHCD (Ours) & 1.84$\times$ & \textbf{1.95$\times$} \\
\bottomrule
\end{tabular}
\caption{Inference overhead relative to base decoding with Qwen3-VL-8B (lower is better).}
\label{tab:efficiency}
\end{table}

\paragraph{General video understanding.}
Table~\ref{tab:general_results} shows that these gains do not come at the cost of broader capability. On Qwen3-VL-8B, RHCD obtains the best hallucination and temporal averages and ties TCD on general understanding. On LLaVA-OneVision-2-8B, it leads the first two and trails SEASON by 0.1 on the third.

\begin{table}[!t]
\centering
\fontsize{9}{10}\selectfont
\setlength{\tabcolsep}{6pt}
\begin{tabular}{@{}lc@{}}
\toprule
Head selection & VideoHallucer \\
\midrule
Base & 73.94 \\
RHCD (dynamic) & \textbf{77.34} \\
Fixed (most frequent on VideoHallucer) & 76.12 \\
Fixed (most frequent on Video-MME) & 76.25 \\
Random & 75.04 \\
\bottomrule
\end{tabular}
\caption{Dynamic versus fixed retrieval-head selection on VideoHallucer with Qwen3-VL-8B (L17--24, $K=4$). Fixed settings use the four heads per layer most frequently selected by RHCD on the indicated benchmark.}
\label{tab:dynamic-heads}
\end{table}

\paragraph{Inference efficiency.}
Table~\ref{tab:efficiency} reports the overhead relative to base decoding. RHCD additionally computes a reference anchor and selects heads online, but it reuses the cache before the intervened layers and requires no perturbation or re-encoding of the video input. It is slightly slower than TCD on short-answer QA, the cheapest method for long captioning, and far cheaper than SEASON in both settings. Combined with its accuracy gains, RHCD offers the best overall trade-off between faithfulness and cost.

\subsection{Analysis of Retrieval Heads}

\paragraph{Visual evidence localization.}
Figure~\ref{fig:visualization} shows an open-ended example in which the base model hallucinates a ``dinosaur-like figure,'' whereas RHCD correctly identifies a ``small green turtle figure.'' Compared with the original attention, the selected retrieval heads focus more clearly on the subject referred to by the text: for the hallucinated phrase, their attention concentrates on a local part of the object, while for the faithful phrase it covers the complete subject.

\paragraph{Dynamic versus fixed heads.}
Table~\ref{tab:dynamic-heads} tests whether retrieval heads can be fixed in advance. We fix the four heads per layer most frequently selected by RHCD, counted either on VideoHallucer itself (in-dataset statistics) or on Video-MME (cross-dataset transfer), and apply them to every sample and position. Both fixed settings recover only part of the gain (76.12 and 76.25 vs.\ 77.34), and random heads help even less (75.04). Transferred heads match in-dataset ones, suggesting that some retrieval heads are shared across datasets, while dynamic selection performs better still, showing the added benefit of per-sample, per-token adaptation.

\subsection{Ablation Studies}

\begin{table}[!t]
\centering
\fontsize{9}{10}\selectfont
\setlength{\tabcolsep}{7pt}
\begin{tabular}{@{}lccc@{}}
\toprule
Setting & VidHalluc & VideoHallucer & Avg. \\
\midrule
\multicolumn{4}{@{}l}{\textit{Intervention stage}} \\
L1--8   & 82.66 & 74.76 & 78.71 \\
L9--16  & 84.71 & 75.82 & 80.27 \\
\textbf{L17--24} & \textbf{85.18} & \textbf{77.34} & \textbf{81.26} \\
L25--36 & 81.89 & 74.19 & 78.04 \\
\midrule
\multicolumn{4}{@{}l}{\textit{Retrieval-head scoring}} \\
Visual mass & 83.98 & 76.01 & 80.00 \\
JSD $\times$ mass & 84.79 & 76.27 & 80.53 \\
\textbf{JSD} & \textbf{85.18} & \textbf{77.34} & \textbf{81.26} \\
\midrule
\multicolumn{4}{@{}l}{\textit{Counterfactual suppression}} \\
Whole head & 84.35 & 76.50 & 80.43 \\
\textbf{Visual readout} & \textbf{85.18} & \textbf{77.34} & \textbf{81.26} \\
\bottomrule
\end{tabular}
\caption{Ablation of RHCD with Qwen3-VL-8B. Bold setting names mark the default configuration, and bold scores mark the best result in each group.}
\label{tab:ablation}
\end{table}

\begin{figure}[!t]
    \centering
    \includegraphics{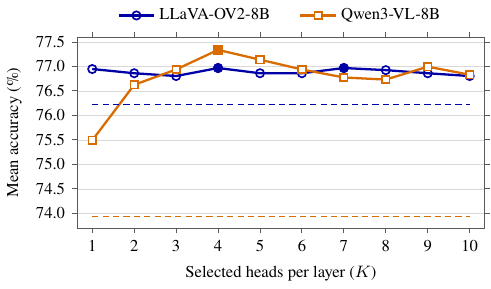}
    \caption{Effect of the number of selected heads per layer ($K$) on VideoHallucer. Dashed lines denote the base models, and filled markers indicate the best $K$.}
    \label{fig:topk-sensitivity}
\end{figure}

\begin{figure}[!t]
\centering
    \includegraphics{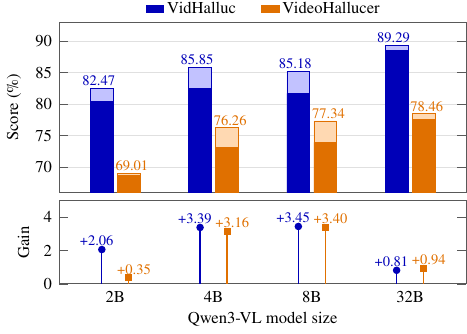}
\caption{Effect of model scale on Qwen3-VL. Dark bars denote the base models and light segments the gains from RHCD; the lower axis magnifies the gains.}
\label{fig:ablation-scale}
\end{figure}

\paragraph{Intervention design.}
Table~\ref{tab:ablation} ablates the intervention stage, head-scoring criterion, and counterfactual construction. Intervening in L17--24 performs best on both benchmarks, consistent with the retrieval stage identified by our flow analysis, whereas the final consolidation stage (L25--36) brings almost no gain. Earlier layers also help less, as the query does not yet access visual evidence selectively there. JSD outperforms both visual mass and JSD$\times$mass, indicating that how the query redirects visual attention matters more than how much attention is paid to visual tokens. Removing only the visual readout is also better than suppressing the whole head, showing the benefit of preserving non-visual computation.

\paragraph{Number of retrieval heads.}
Figure~\ref{fig:topk-sensitivity} varies $K$ from 1 to 10. RHCD improves both backbones for every $K$. Qwen3-VL peaks at $K=4$ and declines only mildly for larger $K$, while LLaVA-OneVision varies by less than 0.2 points across all values. We therefore use $K=4$ as a shared, sparse setting.

\paragraph{Model scale.}
Figure~\ref{fig:ablation-scale} applies RHCD to Qwen3-VL from 2B to 32B, mapping the retrieval layers by relative depth. RHCD improves every scale, with gains of 1.21, 3.27, 3.43, and 0.88 points averaged over VidHalluc and VideoHallucer. The 4B and 8B models benefit most, whereas the weaker 2B and the stronger 32B models gain less, suggesting that RHCD helps most when retrieval is capable but not yet fully robust.

\section{Conclusion}

We uncover a coarse-to-fine visual evidence pathway in VideoLLMs, progressing from visual organization to query-conditioned retrieval and answer consolidation. Guided by this finding, RHCD dynamically selects retrieval heads and contrasts normal decoding with a counterfactual branch that removes their visual readout. Results across architectures, scales, and benchmarks show that retrieval-stage intervention improves visual faithfulness without training or input perturbation. RHCD still requires a second decoding branch and relies on the retrieval layer range, $K$, $\rho$, and $\alpha$; locating retrieval heads automatically across architectures is a promising direction for future work.

\section*{Acknowledgments}
This work was supported by the National Natural Science Foundation of China under Grants 62676426, 62572480, and 62506371.

\bibliography{aaai2027}

\end{document}